\documentclass[conference]{IEEEtran}
\IEEEoverridecommandlockouts

\usepackage{cite}
\usepackage{amsmath,amssymb,amsfonts}
\usepackage{algorithmic}
\usepackage{graphicx}
\usepackage{textcomp}
\usepackage{xcolor}
\def\BibTeX{{\rm B\kern-.05em{\sc i\kern-.025em b}\kern-.08em
    T\kern-.1667em\lower.7ex\hbox{E}\kern-.125emX}}

\usepackage{booktabs}
\usepackage{algorithm}
\usepackage{algorithmic}
\usepackage{amsmath}
\usepackage{amssymb}

\begin{document}

\title{Online Streaming Feature Selection Based on Pareto-Markov Blanket\\
}

\author{
\IEEEauthorblockN{1\textsuperscript{st} Qingxu Xian}
\IEEEauthorblockA{\textit{College of Computer and Information Science,} \\
\textit{Southwest University,}\\
Chongqing, China, \\
xyaelqox@email.swu.edu.cn}
\and
\IEEEauthorblockN{2\textsuperscript{nd} Wenbo Zhang}
\IEEEauthorblockA{\textit{College of Computer and Information Science,} \\
\textit{Southwest University,}\\
Chongqing, China \\
z13996091260@email.swu.edu.cn}

\thanks{This work was supported by the Fundamental and Interdisciplinary Disciplines Breakthrough Plan of the Ministry of Education of China under Grant JYB2025XDXM701, and the Chengdu Science and Technology Program under Grant No. 2026-YF11-00031-HZ.}
\thanks{$^{*}$\textit{Corresponding author: Qingxu Xian (xyaelqox@email.swu.edu.cn).}}
}

\maketitle

\begin{abstract}
Online streaming feature selection (OSFS) is critical for handling high-dimensional data where features arrive dynamically and the full feature space is unknown. Nevertheless, most existing OSFS algorithms assess feature importance based merely on a single metric. Pareto-based methods eliminate redundancy solely via heuristic rules without statistical independence test support, which tends to yield insufficiently compact feature subsets. To address these limitations, this paper proposes a Pareto-Markov blanket guided online streaming feature selection algorithm, termed PMOSFS. The proposed algorithm adopts a two-stage online framework. In the first stage, a multi-objective measurement system of the Pearson correlation coefficient, maximum information coefficient, and Fisher score is constructed. Pareto non-dominated sorting is utilized to rapidly filter weakly-relevant features. In the second stage, redundant features are rigorously removed using conditional independence tests grounded in Markov blanket theory. Extensive experiments on six real-world datasets demonstrate that PMOSFS achieves overall superior performance compared with seven state-of-the-art competing OSFS algorithms.

\end{abstract}


\section{Introduction}
With the advent of the era of big data, high-dimensional data have become more complex and dynamic~\cite{wu:26a,38,wu:26b,39,40}. Such data are becoming increasingly prevalent across diverse domains~\cite{luo:20a,37,wu:21b,52,63}, including healthcare, social media, and e-commerce~\cite{wu:21a,26,51,53,62}. However, a large number of redundant or irrelevant features not only increase computational costs but also tend to trigger the curse of dimensionality~\cite{4,wu:25d,32,wu:22f,25,54,61}, thereby significantly degrading overall model performance~\cite{17,you:24,zhuo:25,liang:23,wu:22h,23,41,50}. As a core technique for reducing data dimensionality and enhancing model generalization~\cite{sang:26,wu:22g,21,42,49}, feature selection aims to identify the smallest subset of features with the strongest predictive power from the original high-dimensional feature set~\cite{wang:26,cao:24,luo:21f,wu:23f,43,48}.

Traditional feature selection methods typically assume that all features are available a priori~\cite{wu:13,xu:23a,1,36,35}, and identify the optimal subset through exhaustive or heuristic search. However, in many real-world applications~\cite{2,34,3,55,60}, features are not obtained all at once but rather generated dynamically over time and streamed into the system~\cite{luo:23a,33,luo:23b,31,44,47}, rendering the assumption of a static feature space invalid~\cite{he:21, wu:24b}. Such scenarios, characterized by a fixed number of samples, continuously growing feature dimensionality~\cite{30,5,29}, and an unknown full feature space, are referred to as streaming feature scenarios~\cite{wu:19a,xu:23b,6,28,27,56,59}, and the corresponding problem is known as Online streaming feature selection (OSFS)~\cite{wu:13,7,luo:21,wu:23a,24}.

In recent years, many OSFS algorithms have been proposed, such as  Grafting~\cite{perkins:03}, Alpha-investing~\cite{zhou:05}, OSFS~\cite{wu:13}, Fast-OSFS~\cite{wu:13}, SAOLA~\cite{yu:16}, OSFASW~\cite{you:19}, OFS\_A3M~\cite{zhou:19}, and OHSFS~\cite{zhou:24}. Notably, OSFS algorithms face two core challenges: first, making immediate retain-or-discard decisions for streaming features upon arrival~\cite{wu:25a,13,17}; and second, eliminating redundancy under limited computational resources while maintaining both the predictive performance and stability of the selected subset~\cite{yang:24,8,wu:25a,9,22,45,46}. Existing methods each have limitations. Markov blanket-based algorithms (e.g., OSFS, FastOSFS) evaluate feature relevance with a single metric, which easily leads to biased feature assessment~\cite{wu:23b,18,16,12,57,58}. Although NSOFS~\cite{hashemi:24} mitigates the single-metric limitation using multi-objective optimization and Pareto sorting, its redundancy removal depends purely on heuristic rules lacking statistical independence guarantees. As a result, the obtained feature subsets are less compact than those identified by Markov blanket-based approaches.

To address these limitations, this paper proposes PMOSFS, a Pareto-Markov blanket based online streaming feature selection algorithm. PMOSFS adopts a two-stage cascaded online framework. The first stage leverages Pareto non-dominated sorting with a multi-objective metric system to filter weakly relevant features and retain non-dominated highly relevant candidates, mitigating bias from single-metric evaluation. The second stage removes redundancy using Markov blanket theory: it first examines whether each incoming feature is redundant conditioned on the current subset, then re-evaluates the redundancy of existing features given the updated subset. The main contributions are summarized as follows:

\begin{itemize}
\item[a)] We propose PMOSFS, an online streaming feature selection algorithm for handling streaming features.
\item[b)] We present the detailed design and analysis of PMOSFS.
\item[c)] Experimental results on six real‑world datasets show that PMOSFS outperforms the other seven comparison algorithms.
\end{itemize}

\section{Related Work}
Online streaming feature selection is an important research branch in feature selection~\cite{xu:25a,10,11,wu:22c,20}, targeting scenarios where features arrive dynamically and the complete feature space remains unknown~\cite{zhou:21, xu:25b}. A variety of mature OSFS algorithms have been developed in this field~\cite{wu:13,yu:16,zhou:24,14,wu:24a,15}. Wu et al.~\cite{wu:13} proposed the classic OSFS framework, which identifies and removes irrelevant and redundant features via online correlation‑redundancy analysis. Targeting large-scale data, Yu et al.~\cite{yu:16} presented the SAOLA algorithm, which maintains a compact model throughout training via pairwise comparisons. To reduce feature subset size, You et al.~\cite{you:19} developed OSFASW with an adaptive sliding‑window sampling strategy. Zhou et al. further proposed OHSFS~\cite{zhou:24}, an algorithm dedicated to heterogeneous streaming features of unknown types that performs parameter-free online screening using dual MIC metrics.


To address the limitations of single-metric evaluation, Hashemi et al.~\cite {hashemi:24} proposed NSOFS, which pioneers the integration of Pareto non-dominated sorting into streaming feature selection. This method builds a multi-objective evaluation space using the Pearson correlation coefficient, maximum information coefficient, and Fisher score, maintains a non‑dominated feature set online, and eliminates approximate redundant features via crowding distance. Despite its high computational efficiency and robustness to feature arrival order, its redundancy removal is purely governed by heuristic distance rules defined in the objective space and lacks theoretical guarantees from statistical independence tests. Consequently, statistically redundant features may persist within the final feature subset.

To address the deficiencies of existing algorithms in comprehensive feature evaluation and theoretically rigorous redundancy removal, this paper proposes the PMOSFS algorithm. It adopts a two-stage pipeline: the first stage identifies relevant features via Pareto non-dominated sorting, and the second stage eliminates redundant features using Markov blanket reduction. This design retains theoretical soundness for redundancy elimination while boosting computational efficiency.

\section{Preliminaries}
\subsection{Fundamental Definitions for Streaming Features}

\vspace{0.5em}
\textbf{\textit{Definition 1} (Streaming Features~\cite{wu:13,wu:22c}).}
Given an instance set containing $M$ samples and an overall feature set $F$ with $N$ candidate features.
Denote $F=\{F_1,F_2,\dots,F_N\}$, where each feature $F_n = [f_{1,n},f_{2,n},\dots,f_{M,n}]^\top$, $n\in\{1,2,\dots,N\}$, is an $M$-dimensional vector corresponding to all $M$ instances.
Under the streaming‑feature setting, elements of $F$ arrive sequentially.
At timestamp $n$, only the incoming feature $F_n$ can be accessed, while the total number $N$ of features remains unknown in advance.





Let $\hat{S}_{n-1}'$ denote the set of pre‑processed streaming features filtered out from $\{\hat{F}_1',\hat{F}_2',\dots,\hat{F}_{n-1}'\}$ up to timestamp $n-1$. Several definitions regarding $\hat{F}_n'$ and $\hat{S}_{n-1}'$ at timestamp $n$ are provided below.

\vspace{0.5em}
\textbf{\textit{Definition 2} (Irrelevant Feature~\cite{wu:22c}).}
$\hat{F}_n'$ is an irrelevant feature to $C$, if
\begin{equation}
\forall \zeta \subseteq \hat{S}_{n-1}' \text{ s.t. } P\big(C \mid \zeta, \hat{F}_n'\big) = P(C \mid \zeta).
\label{eq:10}
\end{equation}

\vspace{0.5em}
\textbf{\textit{Definition 3} (Markov Blanket~\cite{wu:13,wu:22c}).}
At timestamp $n-1$, the Markov blanket for target $C$, denoted as $M_B(C)_{n-1}$, is a subset of $\hat{S}_{n-1}'$ such that $M_B(C)_{n-1} \subseteq \hat{S}_{n-1}'$ and satisfies
\begin{equation}
\begin{aligned}
&\forall \zeta \subseteq \hat{S}_{n-1}' - M_B(C)_{n-1} \\
&\text{s.t. } P(C|M_B(C)_{n-1},\zeta) = P(C|M_B(C)_{n-1})
\end{aligned}
\label{eq:11}
\end{equation}
where $\hat{S}_{n-1}' - M_B(C)_{n-1}$ denotes the subset of $\hat{S}_{n-1}'$ excluding $M_B(C)_{n-1}$.

\vspace{0.5em}
\textbf{\textit{Definition 4} (Redundant Completed Streaming Features~\cite{wu:22c}).}
At timestamp $n$, provided that $\hat{F}_n'$ is not irrelevant with respect to target $C$, the redundant pre‑processed streaming features for $C$ meet the following conditions
\begin{equation}
\begin{gathered}
\forall R \in M_B(C)_{n-1} \bigcup \{\hat{F}_n'\}, \\
\ \exists \zeta \subseteq M_B(C)_{n-1} \bigcup \{\hat{F}_n'\} - \{R\} \\
s.t.\> P(C|R,\zeta) = P(C|\zeta)
\end{gathered}
\end{equation}
where $R$ denotes a redundant pre‑processed streaming feature for target $C$, while $M_B(C)_{n-1} \bigcup \{\hat{F}_n'\} - \{R\}$ stands for the subset obtained by removing $\{R\}$ from $M_B(C)_{n-1} \bigcup \{\hat{F}_n'\}$.

\subsection{Fundamentals of Pareto Optimization}
Multi‑objective optimization problems (MOPs) address complex NP‑hard tasks. Unlike single‑objective optimization, which returns one global optimum, MOPs cannot optimize all objectives at once and instead yield a set of trade‑off solutions called the Pareto optimal set~\cite{hashemi:24}.

\vspace{0.5em}
\textbf{\textit{Definition 5} (Pareto Dominance Relation~\cite{hashemi:24,kashef:19}).}
Given two evaluation vectors $\boldsymbol{v}=(v_1, v_2, \dots, v_m)$ and $\boldsymbol{u}=(u_1, u_2, \dots, u_m)$ associated with two streaming features, the following two conditions should hold simultaneously:
\begin{equation}
\forall j \in \{1,2,\dots,m\}: v_j \ge u_j \;\land\; \exists j\in\{1,2,\dots,m\}: v_j > u_j.
\label{eq:2}
\end{equation}
Namely, $\boldsymbol{v}$ is at least as good as $\boldsymbol{u}$ on all evaluation dimensions and strictly better on at least one dimension; in this case, $\boldsymbol{v}$ Pareto‑dominates $\boldsymbol{u}$, written as $\boldsymbol{u}\prec \boldsymbol{v}$. As features have different strengths across dimensions, a single scalar cannot assess feature quality. Pareto dominance offers a relative comparison rule and acts as the theoretical basis for picking trade‑off candidates.

\vspace{0.5em}
\textbf{\textit{Definition 6} (Pareto Optimal Set and Non‑dominated Front~\cite{hashemi:24}).}
A candidate feature is non-dominated if no other feature in the pool can Pareto-dominate it. All non-dominated features constitute the Pareto optimal set, and their mapping within the multi-objective evaluation space yields the non-dominated front (Pareto front).

\begin{figure*}[t]
\centering
\includegraphics[width=1.0\textwidth]{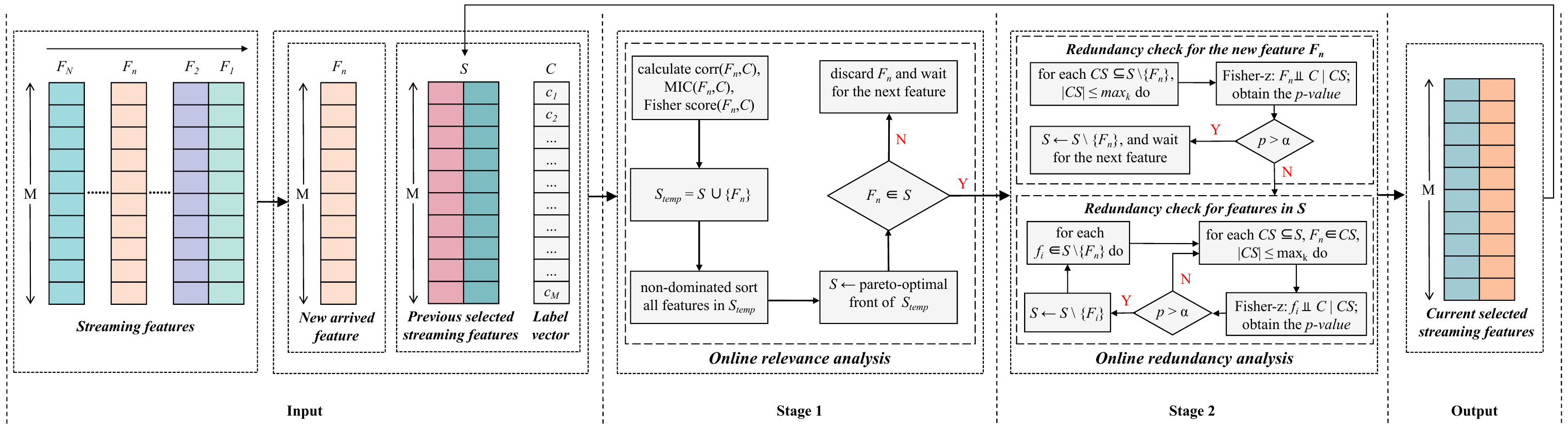}
\caption{The overall framework of the proposed PMOSFS algorithm.}
\label{PMOSFS_algorithm}
\end{figure*}

\section{Proposed Algorithm}
The overall framework of the proposed PMOSFS algorithm is illustrated in Fig.~\ref{PMOSFS_algorithm}. For the online streaming feature selection task, the algorithm consists of two stages: online relevance analysis and online redundancy analysis, which are performed sequentially in two stages for each incoming feature to progressively obtain the optimal feature subset.

\subsection{Online Relevance Analysis}
The objective of this stage is to employ the Pareto non-dominated strategy for preliminary screening of streaming features. For each incoming feature, three evaluation metrics, i.e., the Pearson correlation coefficient, maximal information coefficient (MIC), and Fisher score, are calculated sequentially. Afterwards, the feature is added to the candidate set for non‑dominated sorting. Only features on the Pareto front are retained, while dominated features with low relevance are eliminated. The calculation formulas for the above three metrics are given below.

The maximal information coefficient (MIC) measures the association between features and class labels. For random variables $X$ and $Y$, MIC is defined as:
\begin{equation}
\text{MIC}(X,Y) = \max_{|X||Y|<T} \frac{MI(X,Y)}{\log_2(\min(|X|,|Y|))},
\label{eq:mic}
\end{equation}
where $X,Y$ are $n$-dimensional feature vectors; $|X|$ and $|Y|$ denote the bin numbers; parameter $T$ is the upper bound for the $X\times Y$ grid partition, which adapts to the sample size; $MI(X,Y)$ denotes the mutual information between $X$ and $Y$. MIC can capture both linear and nonlinear associations among variables, with a value range of $[0,1]$. A value close to $1$ indicates strong correlation, whereas $0$ means independence. In this paper, MIC is utilized to evaluate the relevance between features and class labels.

The Pearson correlation coefficient characterizes the linear correlation between features and class labels, and its formula is:
\begin{equation}
\text{corr}(X,Y) = \frac{\text{Cov}(X,Y)}{\sigma_X\sigma_Y},
\label{eq:pearson}
\end{equation}
where $\text{Cov}(X,Y)$ is the covariance of $X$ and $Y$, and $\sigma_X$, $\sigma_Y$ are their corresponding standard deviations.

As a classic supervised filter‑based feature evaluation criterion, the Fisher score for feature $f$ is formulated as:
\begin{equation}
\text{Fisher score}(f) = \frac{\sum_{k=1}^c n_k(\mu_k-\mu)^2}{\sigma^2},
\label{eq:fisher}
\end{equation}
where $\mu$ and $\sigma^2$ are the mean and standard deviation of feature $f$, respectively; $c$ is the total number of classes; $n_k$ is the number of samples belonging to the $k$-th class; and $\mu_k$ represents the feature mean of samples from the $k$-th class.

For each incoming streaming feature $F_n$, the values of the Pearson correlation coefficient, MIC, and Fisher score are stored in objective vectors $G1_n$, $G2_n$, and $G3_n$, which act as the objective functions for multi‑objective optimization.
The candidate feature set $S$ is initialized to empty. Since Pareto‑dominance evaluation requires at least two features for pairwise comparison, with only one feature available, no dominance test can be conducted and the first incoming feature $F_1$ is directly admitted to the candidate set. Its objective values with respect to class label $C$ are computed and stored for subsequent sorting.

After computing and storing the objective values of $F_n$, we add $F_n$ into $S$ and perform non‑dominated sorting over all features within $S$ to obtain the Pareto‑optimal set. This set consists of all non‑dominated features and serves as candidate features at timestamp $n$. Dominated features are regarded as low‑utility ones and removed from $S$, with their corresponding metric entries deleted from the objective vectors.

\begin{table}[t]
\caption{Pseudocode of PMOSFS}
\begin{tabular*}{\columnwidth}{@{\extracolsep {\fill}} l@{\quad} l@{}}
\toprule
\multicolumn{2}{l}{\textbf{Algorithm 1: PMOSFS}} \\
\midrule
1  & initialize $S = \emptyset$, $C$, $\alpha=0.05$, $\max_k=3$; \\
2  & while the feature stream keeps active do \\
3  & \quad receive a streaming feature $F_n$ \\
4  & \quad /* \textit{stage 1: Online Relevance Analysis.} */ \\
5  & \quad Calculate $\text{corr}(F_n, C)$, $\text{MIC}(F_n, C)$ and $\text{Fisher score}(F_n, C)$ \\
   & \quad\quad\quad\quad\quad to form objective vector $[G1_n, G2_n, G3_n]$ \\
6  & \quad $S_{\text{temp}} = S \cup \{F_n\}$ \\
7  & \quad Perform non-dominated sorting on all features in $S_{\text{temp}}$ \\
8  & \quad $S \gets$ Pareto-optimal front of $S_{\textit{temp}}$ (remove all dominated features) \\
9  & \quad if $F_n \notin S$ then \\
10 & \quad\quad continue \\
11 & \quad end if \\
12 & \quad /* \textit{stage 2: Online Redundancy Analysis.} */ \\
13 & \quad /* \textit{Redundancy check for the new feature $F_n$.} */ \\
14 & \quad $isRedundant \gets \text{False}$ \\
15 & \quad Enumerate all $CS \subseteq S \setminus \{F_n\}$ with $|CS| \leq max_k$ \\
16 & \quad for each conditioning subset $CS$ do \\
17 & \quad\quad Conduct Fisher-z test for $F_n \perp\!\!\!\perp C \mid CS$ \\
18 & \quad\quad if conditional independence holds at significance $\alpha$ then \\
19 & \quad\quad\quad $isRedundant \gets \text{True}$ \\
20 & \quad\quad\quad break \\
21 & \quad\quad end if \\
22 & \quad end for \\
23 & \quad if $isRedundant$ then \\
24 & \quad\quad $S \gets S \setminus \{F_n\}$ \\
25 & \quad\quad continue \\
26 & \quad end if \\
27 & \quad /* \textit{Redundancy check for features in $S$.} */ \\
28 & \quad for each feature $f_i \in S \setminus \{F_n\}$ do \\
29 & \quad\quad Enumerate all $CS \subseteq S$ with $F_n \in CS$ and $|CS| \leq max_k$ \\
30 & \quad\quad for each conditioning subset $CS$ do \\
31 & \quad\quad\quad Conduct Fisher-z test for $f_i \perp\!\!\!\perp C \mid CS$ \\
32 & \quad\quad\quad if conditional independence holds at significance $\alpha$ then \\
33 & \quad\quad\quad\quad $S \gets S \setminus \{f_i\}$ \\
34 & \quad\quad\quad\quad break \\
35 & \quad\quad\quad end if \\
36 & \quad\quad end for \\
37 & \quad end for \\
38 & \quad output the current optimal feature subset $S$ \\
39 & end while \\
\bottomrule
\end{tabular*}
\label{PSEUDOCODE}
\end{table}

\subsection{Online Redundancy Analysis}

The core objective of this stage is to perform redundancy verification for the feature subset $S$ output by the online relevance‑analysis stage based on the Markov blanket theory (\textit{Definition 3}).
Let $M_B(C)_{n-1}\subseteq S$ denote the Markov blanket corresponding to class label $C$, which satisfies the fundamental Markov‑blanket property:
$\forall \zeta \subseteq S-M_B(C)_{n-1},\quad P\bigl(C\mid M_B(C)_{n-1},\zeta\bigr)=P\bigl(C\mid M_B(C)_{n-1}\bigr)$.

For each newly incoming feature $F_n$ passing preliminary relevance screening, the algorithm first judges whether $F_n$ is redundant with respect to current selected subset $S$.
It enumerates all conditioning subsets $CS\subseteq S\setminus\{F_n\}$ subject to $|CS|\le max\_k$, and tests the conditional‑independence relation $F_n \perp\!\!\!\perp C \mid CS$.
If $\exists\, CS\subseteq S$ with $|CS|\le max\_k$ such that $F_n \perp\!\!\!\perp C \mid CS$, i.e. $P(C\mid CS,F_n)=P(C\mid CS)$, the predictive information of $F_n$ is fully covered by $S$, and $F_n$ is marked as redundant and discarded directly.

If $F_n$ is non‑redundant, perform $S\leftarrow S\cup\{F_n\}$.
Subsequently, we check whether legacy features inside $S$ become redundant after incorporating $F_n$.
For each legacy feature $f_i\in S$, only conditioning subsets satisfying $F_n\in CS$ are considered.
If $\exists\, CS$ subject to $F_n\in CS$ such that $f_i \perp\!\!\!\perp C \mid CS$, i.e. $P(C\mid CS,f_i)=P(C\mid CS)$, we set $S\leftarrow S-\{f_i\}$. Conditional independence is judged by the Fisher‑$z$ test. Given a test feature $X$, the class label $Y$, and a conditioning subset $CS$, the partial correlation coefficient $r$ is first computed from the inverse covariance matrix, followed by the Fisher‑$z$ transformation:
\begin{equation}
z = \frac{1}{2}\ln\frac{1+r}{1-r}, \quad W = \sqrt{N - |CS| - 3} \cdot z
\label{eq:fisherz}
\end{equation}
where $N$ denotes the number of samples, and $|CS|$ denotes the size of the conditioning subset. Given a significance level $\alpha$, if the magnitude of statistic $|W|$ is smaller than the critical value of the standard normal distribution, the null hypothesis of conditional independence is accepted and the tested feature is regarded as redundant.

After performing redundancy verification for each feature in $S$, the optimal feature subset $S$ is output, and the algorithm awaits the arrival of the next feature. The pseudo-code of the PMOSFS algorithm is presented in Table~\ref{PSEUDOCODE}.

\section{Experiments and Results}
In this section, we conduct a set of comparative experiments to comprehensively evaluate and verify the effectiveness of the proposed method.

\subsection{Experimental Settings}
\subsubsection{Datasets} 
We conduct experiments on six public datasets. The streaming feature scenario is simulated by observing features one by one in their original order. Detailed descriptions of each dataset are presented in Table~\ref{dataset}.

\begin{table}[t]
\centering
\caption{Dataset}
\setlength{\tabcolsep}{10pt}
\begin{tabular}{ccccc}
\toprule
Mark & Datasets & Instances & Features & Classes \\
\midrule
D1 & sonar & 208 & 60 & 2 \\
D2 & wdbc & 569 & 30 & 2 \\
D3 & DriveFace & 606 & 6400 & 3 \\
D4 & urban & 675 & 147 & 9 \\
D5 & vowel0 & 988 & 13 & 2 \\
D6 & madelon & 2600 & 500 & 2 \\
\bottomrule
\end{tabular}
\label{dataset}
\end{table}

\subsubsection{Baselines} 
We compare the proposed PMOSFS algorithm with seven related state-of-the-art algorithms, including OSFS~\cite{wu:13}, FastOSFS~\cite{wu:13}, SAOLA~\cite{yu:16}, OFS\_A3M~\cite{zhou:19}, OFSS\_FI~\cite{zhou:21}, OHSFS~\cite{zhou:24}, and NSOFS~\cite {hashemi:24}.

\subsubsection{Implementation Details} 
We set $\alpha=0.05$ (common threshold for conditional independence tests) and $max_k=3$, the empirical value from Ref.~\cite{wu:13}. Three classifiers including KNN ($k=3$), SVM (default parameters), and RF (6 trees) are adopted to evaluate the quality of selected features. All features are normalized via the min‑max normalization. We conduct five‑fold cross‑validation in the experiments and report the mean accuracy as well as the standard deviation for each classifier. We run the experiments on a personal computer (AMD Ryzen 7 5800H CPU 3.20 GHz, RAM 16 GB).

\subsection{Performance Comparison}
\subsubsection{Comparison of Prediction Accuracy}

\begin{table*}[t]
\centering
\setlength{\tabcolsep}{2.5pt}
\caption{Classification Accuracy of Different Algorithms with KNN}
\begin{tabular}{ccccccccc}
\toprule
Dataset & OSFS & FastOSFS & SAOLA & OFS\_A3M & OFSS\_FI & OHSFS & NSOFS  & PMOSFS \\
\midrule
D1     & 0.7258 ± 0.0826  & 0.7258 ± 0.0629  & 0.6732 ± 0.0435  & \textbf{0.8415 ± 0.0279}  & 0.6242 ± 0.0715  & 0.7164 ± 0.0277  & 0.6588 ± 0.0214  & \underline{0.7648 ± 0.0392} \\
D2     & 0.9631 ± 0.0065  & \textbf{0.9719 ± 0.0102}  & 0.9086 ± 0.0118  & 0.9632 ± 0.0203  & 0.8790 ± 0.0183  & 0.9508 ± 0.0162  & 0.9298 ± 0.0214  & \underline{0.9641 ± 0.0187}  \\
D3     & 0.9439 ± 0.0131  & 0.9455 ± 0.0200  & 0.9439 ± 0.0177  & 0.9505 ± 0.0188  & 0.9192 ± 0.0224  & 0.9374 ± 0.0266  & \underline{0.9515 ± 0.0180}  & \textbf{0.9555 ± 0.0219} \\
D4     & 0.5526 ± 0.0405  & 0.6044 ± 0.0120  & 0.6074 ± 0.0257  & \underline{0.8415 ± 0.0197}  & 0.5419 ± 0.0225  & 0.7807 ± 0.0506  & 0.7615 ± 0.0290  & \textbf{0.8430 ± 0.0336} \\
D5     & 0.9878 ± 0.0069  & 0.9878 ± 0.0069  & 0.9636 ± 0.0081  & \underline{0.9960 ± 0.0040}  & 0.9443 ± 0.0072  & 0.9879 ± 0.0068  & 0.9433 ± 0.0086  & \textbf{0.9965 ± 0.0038} \\
D6     & 0.5673 ± 0.0144  & 0.5669 ± 0.0185  & 0.5623 ± 0.0261  & 0.5092 ± 0.0093  & 0.5096 ± 0.0176  & 0.6146 ± 0.0138  & \underline{0.6381 ± 0.0085}  & \textbf{0.6662 ± 0.0149} \\
\midrule
Average  & 0.7901  & 0.8004  & 0.7765  & 0.8503  & 0.7364  & 0.8313  & 0.8138  & \textbf{0.8650}  \\
F-rank   & 4.7500  & 4.0000  & 5.9167  & 3.1667  & 7.6667  & 4.3333  & 4.8333  & \textbf{1.3333}  \\
\bottomrule
\end{tabular}
\label{knn_acc}
\end{table*}

\begin{table*}[t]
\centering
\setlength{\tabcolsep}{2.5pt}
\caption{Classification Accuracy of Different Algorithms with SVM}
\begin{tabular}{ccccccccc}
\toprule
Dataset & OSFS & FastOSFS & SAOLA & OFS\_A3M & OFSS\_FI & OHSFS & NSOFS & PMOSFS \\
\midrule
D1     & 0.7256 ± 0.0840  & 0.7447 ± 0.0840  & 0.7456 ± 0.0636  & \underline{0.7836 ± 0.0428}  & 0.7006 ± 0.0755  & 0.7453 ± 0.0233  & 0.7455 ± 0.0672  & \textbf{0.7981 ± 0.0630} \\
D2     & 0.9614 ± 0.0172  & 0.9631 ± 0.0224  & 0.9121 ± 0.0112  & \textbf{0.9772 ± 0.0089}  & 0.9066 ± 0.0109  & 0.9684 ± 0.0172  & 0.9456 ± 0.0139  & \textbf{0.9772 ± 0.0143}  \\
D3     & 0.9241 ± 0.0191  & 0.9455 ± 0.0237  & 0.9439 ± 0.0224  & 0.9340 ± 0.0255  & 0.9093 ± 0.0351  & 0.9176 ± 0.0346  & \underline{0.9456 ± 0.0160}  & \textbf{0.9472 ± 0.0253} \\
D4     & 0.5867 ± 0.0271  & 0.5837 ± 0.0433  & 0.6059 ± 0.0119  & \underline{0.8356 ± 0.0184}  & 0.5578 ± 0.0436  & 0.7738 ± 0.0391  & 0.6919 ± 0.0428  & \textbf{0.8400 ± 0.0246} \\
D5     & 0.9767 ± 0.0093  & 0.9767 ± 0.0093  & 0.9646 ± 0.0078  & \underline{0.9909 ± 0.0050}  & 0.9160 ± 0.0170  & 0.9707 ± 0.0112  & 0.9635 ± 0.0086  & \textbf{0.9939 ± 0.0059} \\
D6     & 0.6042 ± 0.0149  & 0.6092 ± 0.0199  & 0.6238 ± 0.0208  & 0.4912 ± 0.0208  & 0.5162 ± 0.0173 & 0.6700 ± 0.0191  & \underline{0.6719 ± 0.0148}  & \textbf{0.6796 ± 0.0114} \\
\midrule
Average  & 0.7965  & 0.8038  & 0.7993  & 0.8354  & 0.7511  & 0.8410  & 0.8273 & \textbf{0.8727}  \\
F-rank   & 5.5833  & 4.7500  & 4.8333  & 3.4167  & 7.8333  & 4.3333  & 4.1667 & \textbf{1.0833}  \\
\bottomrule
\end{tabular}
\label{svm_acc}
\end{table*}

\begin{table*}[t]
\centering
\setlength{\tabcolsep}{2.5pt}
\caption{Classification Accuracy of Different Algorithms with RF}
\begin{tabular}{ccccccccc}
\toprule
Dataset & OSFS & FastOSFS & SAOLA & OFS\_A3M & OFSS\_FI & OHSFS & NSOFS  & PMOSFS \\
\midrule
D1     & 0.7167 ± 0.1050  & 0.7165 ± 0.0621  & 0.6734 ± 0.0474  & \underline{0.7404 ± 0.0407}  & 0.6386 ± 0.0738  & 0.7311 ± 0.0577  & 0.6641 ± 0.0495  & \textbf{0.7453 ± 0.0408} \\
D2     & 0.9420 ± 0.0142  & 0.9473 ± 0.0158  & 0.9034 ± 0.0077  & \textbf{0.9596 ± 0.0162}  & 0.8856 ± 0.0432  & 0.9368 ± 0.0187  & 0.9298 ± 0.0183  & \underline{0.9586 ± 0.0180}  \\
D3     & 0.9307 ± 0.0086  & 0.9472 ± 0.0171  & 0.9406 ± 0.0152  & 0.9291 ± 0.0253  & 0.9209 ± 0.0354  & 0.9439 ± 0.0158  & \textbf{0.9555 ± 0.0169}  & \underline{0.9505 ± 0.0261} \\
D4     & 0.6193 ± 0.0197  & 0.6148 ± 0.0141  & 0.6059 ± 0.0201  & \underline{0.8104 ± 0.0316}  & 0.5752 ± 0.0137  & 0.8084 ± 0.0207  & 0.7600 ± 0.0504  & \textbf{0.8296 ± 0.0331} \\
D5     & 0.9818 ± 0.0052  & 0.9818 ± 0.0052  & 0.9616 ± 0.0108  & 0.9838 ± 0.0074  & 0.9241 ± 0.0153  & \underline{0.9879 ± 0.0025}  & 0.9593 ± 0.0131  & \textbf{0.9929 ± 0.0040} \\
D6     & 0.5723 ± 0.0221  & 0.5600 ± 0.0147  & 0.5746 ± 0.0221  & 0.5038 ± 0.0132  & 0.5077 ± 0.0148  & \textbf{0.6808 ± 0.0108}  & 0.6219 ± 0.0112  & \underline{0.6515 ± 0.0121} \\
\midrule
Average  & 0.7938  & 0.7946  & 0.7766  & 0.8212  & 0.7420  & 0.8482  & 0.8151  & \textbf{0.8547}  \\
F-rank   & 4.7500  & 4.5833  & 5.8333  & 3.8333  & 7.8333  & 3.0000  & 4.6667  & \textbf{1.5000}  \\
\bottomrule
\end{tabular}
\label{rf_acc}
\end{table*}

\begin{table}[t]
\centering
\setlength{\tabcolsep}{7.5pt}
\caption{The Selected Feature Number}
\begin{tabular}{cccccccc}
\toprule
Algorithm & D1 & D2 & D3 & D4 & D5 & D6 & Average \\
\midrule
OSFS        & 4.0    & 3.4    & 4.6    & 4.8    & 4.2    & 14.6   & 5.93   \\
FastOSFS    & 4.2    & 4.0    & 8.2    & 4.0    & 4.4    & 14.8   & 6.60   \\
SAOLA       & 2.0    & 2.2    & 5.6    & 3.0    & 2.8    & 21.2   & 6.13   \\
OFS\_A3M    & 16.6   & 17.8   & 29.2   & 27.4   & 4.0    & 2.8    & 16.30  \\
OFSS\_FI    & 2.6    & 3.2    & 13.2   & 1.8    & 2.4    & 10.0   & 5.53   \\
OHSFS       & 7.2    & 10.8   & 8.0    & 20.8   & 5.0    & 27.2   & 13.17  \\
NSOFS       & 6.2    & 7.6    & 16.2   & 5.4    & 4.8    & 7.2    & 7.90  \\
PMOSFS      & 7.0    & 6.2    & 12.2   & 8.0    & 6.4    & 6.6    & 7.73   \\
\bottomrule
\end{tabular}
\label{feature_num}
\end{table}

Tables~\ref{knn_acc}--\ref{rf_acc} present the classification accuracy of eight online streaming feature selection algorithms with three classifiers: KNN, SVM, and RF. Within each table, the best result for each setting is highlighted in bold, and the second-best result is underlined. We calculate the average classification accuracy and F-rank score for each algorithm over six test datasets. As evidenced by the tabular results, PMOSFS achieves the highest average classification accuracy across all three classifiers, yielding values of 0.8650, 0.8727, and 0.8547, respectively. Meanwhile, it attains the lowest F-rank values of 1.3333, 1.0833, and 1.5000. These observations verify that PMOSFS outperforms all other competing algorithms and delivers superior and robust overall performance under diverse classifier configurations.

\subsubsection{The Selected Feature Number}

Table~\ref{feature_num} details the number of selected features for each algorithm across different datasets. The results demonstrate that PMOSFS, with an average of 7.73 selected features, can identify feature subsets of moderate size while preserving classification performance. It avoids efficiency degradation caused by feature redundancy and prevents critical information loss stemming from insufficient features.

\section{Conclusion}
This paper presents an Online Streaming Feature Selection Based on Pareto‑Markov Blanket algorithm. The algorithm employs a two‑stage online framework to evaluate features that continuously arrive over time. In the online relevance analysis stage, it integrates the Pearson correlation coefficient, maximum information coefficient, and Fisher score to construct a multi‑objective evaluation space. Pareto non-dominated sorting is exploited to preserve strongly relevant features on the non-dominated front, which rapidly filters ineffective features and avoids the bias of single-metric evaluation. In the online redundancy analysis stage, rigorous statistical redundancy pruning is implemented via conditional independence tests grounded in Markov blanket theory. Experimental results on multiple benchmark datasets demonstrate that PMOSFS achieves outstanding performance.


\bibliographystyle{IEEEtran}
\bibliography{IEEEabrv}

\end{document}